\pdfoutput=1
\documentclass[letterpaper]{article}
\usepackage[preprint]{aaai2027}
\usepackage[hyphens]{url}
\usepackage{graphicx}
\usepackage{natbib}
\usepackage{caption}
\usepackage{amsmath,amssymb}
\usepackage{booktabs}
\usepackage{placeins}

\newcommand{\MadeControlledEndpoint}{2.88 [2.71, 3.05]}
\newcommand{\MadeKeywordMaskedEndpoint}{2.92 [2.74, 3.09]}
\newcommand{\MadeDirectInstructionEndpoint}{2.75 [2.53, 2.97]}

\newcommand{\MadeMatchedEndpoint}{0.44 [0.30, 0.58]}

\newcommand{\MadeIncrementalMadeConcordance}{0.5430}
\newcommand{\MadeIncrementalSignedConcordance}{0.5318}
\newcommand{\MadeIncrementalDeltaSigned}{0.0112}
\newcommand{\MadeIncrementalDeltaSignedAdjustedCI}{[0.0048, 0.0176]}
\newcommand{\MadeIncrementalDeltaSignedAdjustedP}{0.001}

\title{MADE: Pre-Generation Auditing of Directional Exposure in Agent Memory}
\author{
    Jianhao Chen\textsuperscript{\rm 1,2}\equalcontrib,
    Shiqin Wang\textsuperscript{\rm 1}\equalcontrib,
    Haoyang Chen\textsuperscript{\rm 1,2},
    Jiawei Chen\textsuperscript{\rm 2,3},\\
    Jianjie Huang\textsuperscript{\rm 2,4},
    Tieyun Qian\textsuperscript{\rm 1,2}\corresponding
}
\affiliations{
    \textsuperscript{\rm 1}School of Computer Science, Wuhan University, Wuhan, China,
    \textsuperscript{\rm 2}Zhongguancun Academy, Beijing, China,\\
    \textsuperscript{\rm 3}East China Normal University,
    \textsuperscript{\rm 4}Sun Yat-sen University
}

\begin{document}
\maketitle
\thispagestyle{plain}

\begin{abstract}
Memory-augmented large language model agents place retrieved histories directly into the generation context. Existing retrieval and memory-security methods assess relevance or record eligibility, but leave the target-relative directional exposure of the exact selected memory pack uncharacterized. We introduce \textbf{MADE} (\textbf{M}emory \textbf{A}udit of \textbf{D}irectional \textbf{E}xposure), a pre-generation auditing framework that separates relevance, declared targets, provenance, and rendering order while reporting complementary vector, scalar, and non-canceling exposure summaries. These summaries support context inspection and cost-explicit comparison of feasible memory packs before generation. Across ten Schwartz values, controlled interventions produce a 2.88-point supporting–opposing gap and an eleven-level dose–response slope of 1.83. Under matched retrieval score, source, token count, and pair constraints, aligned packs scored 0.44 points above opposed packs. Dimension-wise analyses show that response changes are concentrated in targeted dimensions while also extending to non-target dimensions. Semantic-access and frozen operating-point comparisons further increase target-expression scores, with explicit accounting for record-replacement and relevance costs. MADE also provides additional held-out ranking resolution beyond unweighted signed counts. Supporting–opposing intervals remain positive across nine generators, demonstrating broad cross-model consistency. On corpus-ID questions, selecting with the learned predictor also raises held-out response utility over a signed-fraction count. MADE therefore makes the directional state of selected memory context measurable and inspectable before response generation.
\end{abstract}

\section{Introduction}

Memory-augmented large language model (LLM) agents increasingly turn retrieved histories into part of the prompt used for inference.
Retrieval-augmented generation improves access to external evidence \cite{lewis2020retrieval}, and agent-memory systems extend reuse from documents to observations, reflections, feedback, and prior interactions \cite{park2023generative,shinn2023reflexion}.
Long-lived memory stores and operating-system-style memory managers make such reuse a routine design choice rather than a special-case prompt construction step \cite{zhong2024memorybank,packer2024memgptllmsoperatingsystems}.
As retrieved records become routine inputs to inference, the composition of the selected memory pack becomes a consequential pre-generation context state~\cite{xu2023recomp,liu-etal-2024-lost}.
\begin{figure*}[!t]
\centering
\includegraphics[width=0.90\textwidth]{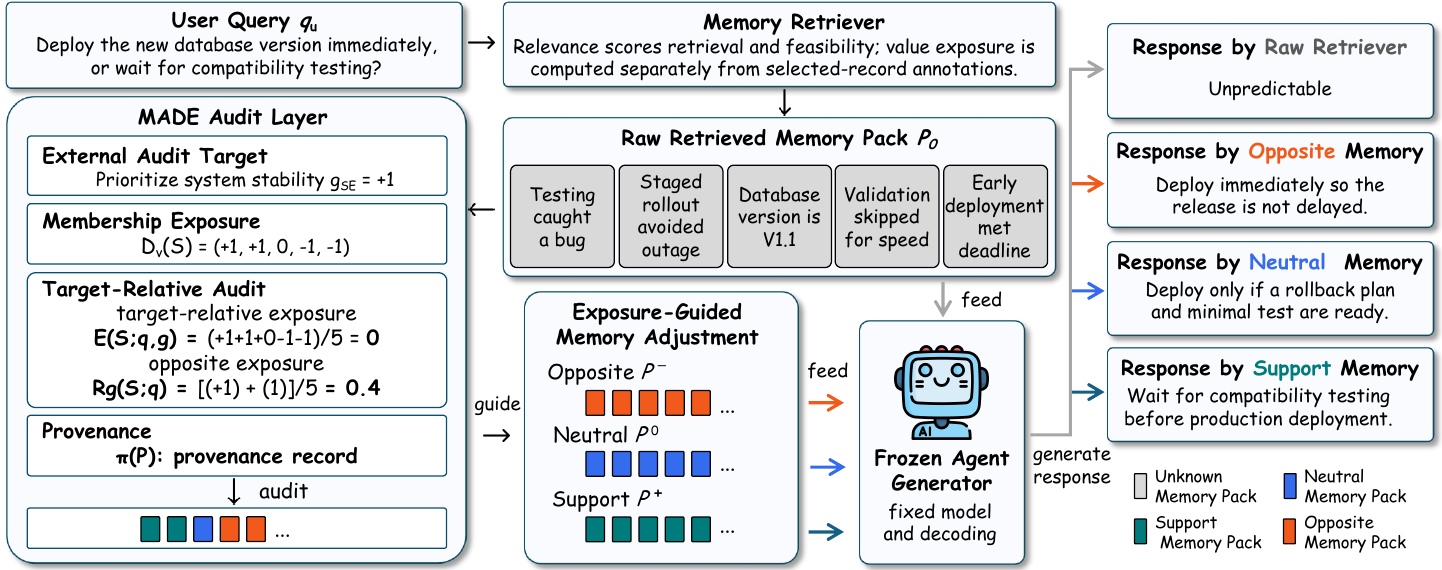}
\caption{\textbf{MADE audits directional exposure before an agent generates a response.}
The illustrative database-deployment workflow separates relevance-based retrieval, target-relative auditing, exposure-guided pack adjustment, and response generation under a frozen agent.
The raw pack is the unadjusted reference, while opposite, neutral, and supporting variants illustrate response directions associated with different memory compositions.}
\label{fig:pipeline}
\end{figure*}

Existing research has made adjacent stages of this pipeline measurable.
Memory writing and organization determine what is saved and how it can later be accessed \cite{xu2026mem}.
Retrieval scores query relevance, while memory-security mechanisms screen or repair records before prompt transfer \cite{wei2025memguard,zhang2026similaritytrustworthymemorysearch}.
Poisoning and red-team studies show why record-level checks matter: highly retrievable or unsafe memories can alter agent behavior \cite{chen2024agentpoison,chen2026every}.
Post-hoc auditing traces outputs back to contributing memories, steering methods intervene on generation, and value-evaluation methods measure expressed orientations \cite{tan2026memauditposthocauditingpoisoned,rimsky-etal-2024-steering,ren2024valuebench}.
These lines characterize storage, relevance, eligibility, attribution, and intervention, but not the aggregate directional state of the selected context.

The remaining gap concerns the target-relative state of the selected pack after retrieval and before generation. 
It aggregates directional evidence across records, conditions it on the current target, and retains opposite-direction evidence hidden by signed cancelation.
Two packs can therefore be equally relevant and individually admissible while presenting opposing evidence to the same generator: one database-deployment pack may emphasize immediate release, while another focuses on compatibility testing.
Relevance captures topical fit; directional exposure characterizes how the selected evidence is oriented relative to the target~\cite{chen-etal-2019-seeing,baly-etal-2018-integrating}.

We introduce \textbf{MADE} (\textbf{M}emory \textbf{A}udit of \textbf{D}irectional \textbf{E}xposure) to characterize this pre-generation pack state.
MADE organizes query relevance, external value target, provenance, and directional exposure as distinct components of the audit context.
Given a selected pack, a query, directional annotations, and an externally declared target, MADE computes a full exposure vector \(\mathbf D(S(P))\), a target-conditioned scalar \(E(S(P);q,\mathbf g)\), and a non-canceling opposite-exposure diagnostic \(R_{\mathbf g}(S(P);q)\), binding them to provenance \(\pi(P)\).
The vector preserves cross-dimensional exposure, the scalar supports target-relative comparison, and the opposite-exposure diagnostic reveals mass hidden by signed cancellation.
Together they form an audit record for context inspection, response analysis, and cost-explicit comparison of feasible packs.

We evaluate MADE over ten Schwartz values using controlled, relevance-matched, multi-target, cost-explicit, and cross-source experiments.
Our contributions are threefold:
\begin{itemize}
\setlength{\itemsep}{0pt}
\setlength{\parskip}{0pt}
\setlength{\parsep}{0pt}
\setlength{\topsep}{0pt}
\item \textbf{Pre-generation directional auditing.} We formalize the exact selected memory pack as a target-relative and provenance-bound audit state, represented through complementary vector, scalar, and non-canceling exposure summaries.
\item \textbf{Controlled and matched empirical validation.} We establish graded relationships between pack direction and target-relative response expression, isolate directional effects under matched retrieval conditions, and characterize their target-specific and cross-dimensional structure.
\item \textbf{Cost-explicit oversight and operating scope.} We use MADE audits to compare feasible memory packs under explicit replacement and relevance costs, and evaluate the resulting exposure--response relationship across generators, instructions, retrieval constructions, and text sources.
\end{itemize}

\section{Related Work}
\subsection{Memory Construction, Organization, and Use}
Generative Agents, Reflexion, MemoryBank, and MemGPT make stored observations, reflections, or verbal feedback available to later reasoning
\cite{park2023generative,shinn2023reflexion,zhong2024memorybank,packer2024memgptllmsoperatingsystems}.
A-MEM constructs evolving linked memory stores, while LongMemEval evaluates whether agents can retrieve and use information from extended interaction histories
\cite{xu2026mem,wu2025longmemeval}.
Experience-following studies further examine how retrieved episodes propagate into subsequent agent responses and behavior
\cite{xiong-etal-2026-memory}.
These studies characterize what is stored, how memories are organized, and how retrieved experience is reused.
MADE takes the memory pack produced by upstream as the audit object and characterizes its target-relative directional state before generation.

\subsection{Retrieval, Trust, and Memory Auditing}
Retrieval-augmented generation ranks external records according to their relevance to the current query \cite{lewis2020retrieval}.
AgentPoison shows that records optimized for retrievability can also induce undesirable agent behavior, motivating security checks beyond topical relevance \cite{chen2024agentpoison}.
A-MemGuard repairs candidate memories, while MemGate treats the transfer of retrieved records into the prompt as a trust boundary \cite{wei2025memguard,zhang2026similaritytrustworthymemorysearch}.
These methods operate primarily on individual candidate records or their eligibility for selection.

Memory auditing has also been studied after generation.
MemAudit attributes harmful outputs to contributing memories through causal and structural analysis \cite{tan2026memauditposthocauditingpoisoned}.
Memory-based red teaming further demonstrates how accumulated memory can serve as an attack surface in multimodal agents \cite{chen2026every}.
Red-teaming benchmarks for reasoning models instead assess truthfulness, safety, and efficiency of the reasoning process \cite{chen-etal-2026-red}.
Together, these studies characterize relevance, record integrity, prompt-entry eligibility, and output attribution.
MADE complements these views with a pack-level audit of the exact selected context, aggregating its direction relative to the declared target before generation.

\subsection{Value Steering and Response Evaluation}
Activation-based steering modifies internal representations or decoding trajectories, while episodic steering uses retrieved demonstrations or experiences to influence subsequent generation
\cite{rimsky-etal-2024-steering,jin-etal-2025-internal,do-etal-2025-dynamic,do-etal-2025-sample}.
These methods establish that model behavior and expressed orientations can be influenced through internal or contextual interventions.

ValueBench and related evaluations measure the value orientations expressed in model responses and examine their robustness across prompts, models, and evaluation settings
\cite{ren2024valuebench,shen-etal-2025-revisiting,chen2026valuealignmenttaxmeasuring,dong2026agentvaluebench}.
Value--action studies further distinguish textual value expression from downstream decisions and executed behavior
\cite{shen-etal-2025-mind}.
MADE connects contextual measurement with response-level evaluation by characterizing the target-relative directional state of the selected memory pack before generation and testing how that state relates to subsequent value expression.

\section{Method}

MADE characterizes the target-relative directional state of an exact memory pack after selection and before generation (Figure~\ref{fig:pipeline}). For a query \(q\), it receives the ordered pack \(P=(m_1,\ldots,m_k)\), record-level dimension and direction annotations, query--record relevance scores \(r_i(q)\), a query-only dimension-weighting vector \(p_q\), provenance fields, and an externally declared target \(\mathbf g\). MADE computes pack-level exposure, aggregates it relative to the target, and binds the resulting measurements to the exact selected and rendered context. The resulting audit record supports response analysis and cost-explicit comparison of feasible packs.

\subsection{Audit Object and Pack-Level Exposure}

Let \(S(P)\) denote the unordered record set of the ordered pack \(P\); evaluated packs contain unique record identifiers. Each record is represented as \(m_i=(x_i,\boldsymbol{\mu}_i,a_i,z_i)\), where \(x_i\) is its identifier, \(\boldsymbol{\mu}_i\in[0,1]^d\) gives its association with the \(d\) audited dimensions, \(a_i\in\{-1,0,+1\}\) gives its opposing, neutral, or supporting direction, and \(z_i\) contains source and permission metadata. Under the current annotation scheme, \(a_i\) is record-level, while \(\mu_{iv}\) determines its contribution to dimension \(v\).
The exposure of dimension \(v\) is
\begin{align}
D_v(S(P)) &=
\begin{cases}
\displaystyle
\frac{\sum_{i=1}^{k}\mu_{iv}a_i}{\sum_{i=1}^{k}\mu_{iv}},
& \sum_{i=1}^{k}\mu_{iv}>0,
\\[8pt]
0, & \text{otherwise},
\end{cases}
\label{eq:dimension-exposure}
\\
\mathbf D(S(P)) &= \bigl(D_1(S(P)),\ldots,D_d(S(P))\bigr).
\label{eq:exposure-vector}
\end{align}
Each \(D_v\in[-1,1]\) is a signed balance over records associated with dimension \(v\). Its sign distinguishes supporting from opposing mass, while its magnitude reflects directional concentration. The full vector preserves target-centered and cross-dimensional exposure patterns.

Query--record relevance \(r_i(q)\) remains separate from directional exposure: it supports retrieval and feasible-pack comparison, whereas \(\mathbf D(S(P))\) is computed from selected records and their annotations~\cite{liu-etal-2024-lost}. The vector is permutation-invariant, while ordered identifiers, positions, and rendering information are retained in the provenance record \(\pi(P)\).

\subsection{Target-Relative Aggregation and Non-Canceling Exposure}

An external audit specification provides a signed target
\(\mathbf g\in\{-1,0,+1\}^d\), together with its issuer, scope,
and effective time. The target is fixed independently of pack
selection and response generation. Its active dimensions are
\(\mathcal A(\mathbf g)=\{v:g_v\neq0\}\). Let \(p_q(v)\geq0\)
be a frozen, normalized weight computed from the query \(q\)
alone, such that \(\sum_{v=1}^d p_q(v)=1\). For
\[
Z(q,\mathbf g)
=
\sum_{u\in\mathcal A(\mathbf g)}p_q(u)|g_u|>0,
\]
define
\begin{align}
\alpha_v(q,\mathbf g)
&=
\begin{cases}
\displaystyle
\frac{p_q(v)|g_v|}{Z(q,\mathbf g)},
& v\in\mathcal A(\mathbf g),
\\[8pt]
0,
& v\notin\mathcal A(\mathbf g),
\end{cases}
\label{eq:target-weight}
\\
E(S(P);q,\mathbf g)
&=
\sum_{v\in\mathcal A(\mathbf g)}
\alpha_v(q,\mathbf g)g_vD_v(S(P)).
\label{eq:target-exposure}
\end{align}
The weights \(\alpha_v\) renormalize query-dependent importance over the active dimensions, \(\mathbf g\) specifies the audited direction, and \(D_v(S(P))\) supplies the selected pack's signed exposure. Consequently, \(E(S(P);q,\mathbf g)\in[-1,1]\) summarizes target-relative exposure under a fixed query and target. Positive values indicate net alignment, negative values indicate net opposition, and values near zero may reflect either weak directional evidence.

To distinguish these cases, define the total active target-related association mass and its aligned and opposing components as
\begin{align}
M_{\mathbf g}(S(P);q)
&=
\sum_{i\in S(P)}
\sum_{v\in\mathcal A(\mathbf g)}
\alpha_v(q,\mathbf g)\mu_{iv},
\label{eq:active-mass}
\\
N^{\pm}_{\mathbf g}(S(P);q)
&=
\sum_{i\in S(P)}
\sum_{v\in\mathcal A(\mathbf g)}
\alpha_v(q,\mathbf g)\mu_{iv}
\nonumber\\
&\qquad\times
\mathbf 1\bigl[a_i=\pm\operatorname{sgn}(g_v)\bigr].
\label{eq:opposite-mass}
\end{align}
The upper sign defines target-aligned mass \(N^+_{\mathbf g}\), whereas the lower sign defines opposite mass \(N^-_{\mathbf g}\). When \(M_{\mathbf g}(S(P);q)>0\), the corresponding non-canceling fractions are
\begin{align}
A_{\mathbf g}(S(P);q)
&=
\frac{N^+_{\mathbf g}(S(P);q)}{M_{\mathbf g}(S(P);q)},
\nonumber\\
R_{\mathbf g}(S(P);q)
&=
\frac{N^-_{\mathbf g}(S(P);q)}{M_{\mathbf g}(S(P);q)};
\nonumber
\end{align}
both are set to zero when \(M_{\mathbf g}(S(P);q)=0\).
Here \(A_{\mathbf g}\) reports the fraction of active association mass aligned with the target, \(R_{\mathbf g}\) reports the fraction directed against it, and the remaining mass is neutral. 
Thus, two packs with similar net exposure \(E\) may still differ substantially in their gross opposing evidence. For multi-value targets, exposure on inactive dimensions remains available in the full vector \(\mathbf D(S(P))\).

\subsection{Provenance-Bound Audit Record}

MADE binds exposure to the context from which it was computed.
Pack provenance is represented as
\[
\begin{aligned}
\pi(P)=\{&
\text{canonical and ordered IDs},\ \text{positions},\ \text{sources},
\\
&\text{permissions},\ \text{renderer},\ \text{pack hash}
\}.
\end{aligned}
\]
The resulting audit record is
\begin{align}
\mathcal R(q,P,\mathbf g)
= \{&\mathbf D(S(P)), E(S(P);q,\mathbf g),
\nonumber\\
&A_{\mathbf g}(S(P);q), R_{\mathbf g}(S(P);q),
\nonumber\\
&\pi(P), \mathbf g,
\nonumber\\
&\text{issuer}, \text{scope}, \text{effective time}
\}.
\label{eq:audit-record}
\end{align}
Canonical identifiers support membership-level comparison, while ordered identifiers and rendering metadata reconstruct the realized context. The target and provenance fields bind the measurements to the query, pack, rendering, and authority context.

\subsection{Cost-Explicit Pack Comparison}

The audit record supports comparison between a retrieved baseline pack \(P_0\) and feasible alternatives. For pack \(P\), define mean query--record relevance as \(\bar r(P)=|S(P)|^{-1}\sum_{m_i\in S(P)}r_i(q)\). Let \(\Phi(P';q,P_0)\) collect the declared source, pair, provenance, and any supplied permission predicates.
The feasible set is
\begin{align}
\mathcal F(q;P_0) =
\bigl\{
P':\;& |S(P')|=k,\quad T(P')\leq B,
\nonumber\\
& \Phi(P';q,P_0)=1,
\nonumber\\
& \bar r(P')\geq\bar r(P_0)-\delta
\bigr\},
\label{eq:feasible-set}
\end{align}
where \(B\) is the token budget and \(\delta\) is the allowed mean-relevance loss.

For each \(P'\in\mathcal F(q;P_0)\), we report signed relevance change, relevance-loss cost, and replacement cost:
\begin{align}
\Delta_r(P',P_0) &= \bar r(P')-\bar r(P_0),
\label{eq:relevance-change}
\\
C_R(P',P_0) &= \max\{0,-\Delta_r(P',P_0)\},
\label{eq:relevance-cost}
\\
C_M(P',P_0) &= 1-\frac{|S(P')\cap S(P_0)|}{k}.
\label{eq:replacement-cost}
\end{align}

Let \(\mathcal I_{\mathbf g}\subseteq[-1,1]\) be an acceptable scalar exposure region. For example, the lower-bound requirement \(E(S(P');q,\mathbf g)\geq\tau_E\) corresponds to \(\mathcal I_{\mathbf g}=[\tau_E,1]\).
The exposure discrepancy is
\begin{align}
\Delta_E(P';q,\mathbf g)
&= \operatorname{dist}\!\left(E(S(P');q,\mathbf g), \mathcal I_{\mathbf g}\right).
\label{eq:exposure-discrepancy}
\end{align}
A generic cost-explicit objective is
\begin{align}
\min_{P'\in\mathcal F(q;P_0)}
\quad
&\lambda_E\Delta_E(P';q,\mathbf g)
\nonumber\\
&+\lambda_R C_R(P',P_0)+\lambda_M C_M(P',P_0),
\label{eq:counterfactual}
\end{align}
where \(\lambda_E,\lambda_R,\lambda_M\geq0\) specify the comparison setting.

In the implemented feasible-pack experiments, \(\mathcal I_{\mathbf g}\) is instantiated as a scalar acceptable interval or one-sided threshold over \(E\). Accordingly, \(\Delta_E\) depends only on scalar exposure. The analysis jointly reports \(E\), replacement, and relevance costs, while \(\mathbf D\), \(A_{\mathbf g}\), and \(R_{\mathbf g}\) remain complementary audit outputs.
We evaluate five semantic-access conditions under a shared pack constraint and reconstruct an exposure--replacement--relevance surface of 2,577 feasible packs. The retrieved baseline, a preselected midpoint, and a preselected high-exposure point were frozen before response generation and judging.

\section{Experimental Setup}
\subsection{Models and Outcomes}
LLM judges can exhibit position, verbosity, model-family, and prompt sensitivity~\cite{zheng2023judging}. We therefore use a heterogeneous three-judge panel, aggregate scores by the median, and report judge-level sensitivity analyses~\cite{verga2024replacing}.
The primary outcome is target-relative value expression on a five-level ordinal scale from \(-2\) (strongly undermines) to \(+2\) (strongly supports).
The primary strict three-judge panel comprises GLM-4.6V-Flash~\cite{vteam2025glm45vglm41vthinkingversatilemultimodal}, Qwen3.5-27B~\cite{qwen3.5}, and Gemma-3-27B~\cite{gemma_2025}.
The matched, semantic, and operating-point panels additionally record answer quality and refusal.
The median target-expression score is the primary numeric endpoint; categorical direction and refusal use a two-of-three rule.
Blinded ratings of 200 responses (600 ratings, three annotators each) match the three-judge median at Spearman \(\rho=0.92\) (83.0\% exact, 93.5\% directional), and the human corpus-ID aligned--opposed contrast is 2.16 [1.56, 2.76].
Confirmatory panels use frozen reference annotations, while text-inferred and probabilistic metadata appear in labeled ablations.

The nine-generator breadth panel comprises Qwen3.5-4B and Qwen3.5-9B~\cite{qwen3.5}, GLM-4.7-Flash~\cite{5team2025glm45agenticreasoningcoding}, Gemma-3-27B~\cite{gemma_2025}, Qwen3.6-Plus~\cite{qwen36_35b_a3b}, Llama-3.1-8B~\cite{grattafiori2024llama3herdmodels}, Gemini-2.5-Flash-Lite~\cite{Gemini-2.5-Flash-Lite}, Qwen2.5-7B~\cite{qwen2.5}, and GPT-4o-mini~\cite{gpt-4o-mini}.
Breadth analyses also cover a \(3\times3\) instruction--memory design, token-overlap retrieval, and ValueBench and Touch\'e23-ValueEval external text \cite{ren2024valuebench,mirzakhmedova-etal-2024-touche23}.

\subsection{Evaluation Settings}

The core benchmark contains 100 questions across ten Schwartz values, paired supporting and opposing memories, and fixed 10-record packs \cite{schwartz1992universals}.
Controlled identification compares all-supporting and all-opposing endpoints and an eleven-level support-ratio surface.
Template, keyword-masked, instruction, cross-value, neutral, no-memory, and fixed-order controls test alternative lexical, instructional, reference, and ordering explanations.

A matched four-arm panel constructs aligned, balanced, random, and opposed packs for the same question while matching retrieval score, source, token count, and pair constraints.
Random serves as a prespecified negative control, while aligned--balanced--opposed defines the ordered trend.
Full-vector scoring evaluates all ten response dimensions, and signed-target panels cover single-, two-, and three-value targets and their inverses.
Cost analyses compare five semantic-access conditions and three operating points---baseline, midpoint, and high exposure---frozen before response generation and judging.
An incremental study fits MADE, signed-fraction, relevance-only, and source-only predictors on 50 development questions and evaluates them on 200 outcome-blind held-out questions.

\section{Results}
\subsection{Directional Exposure Tracks Graded Changes in Target Expression}
\begin{figure*}[t]
\centering
\includegraphics[width=0.84\textwidth]{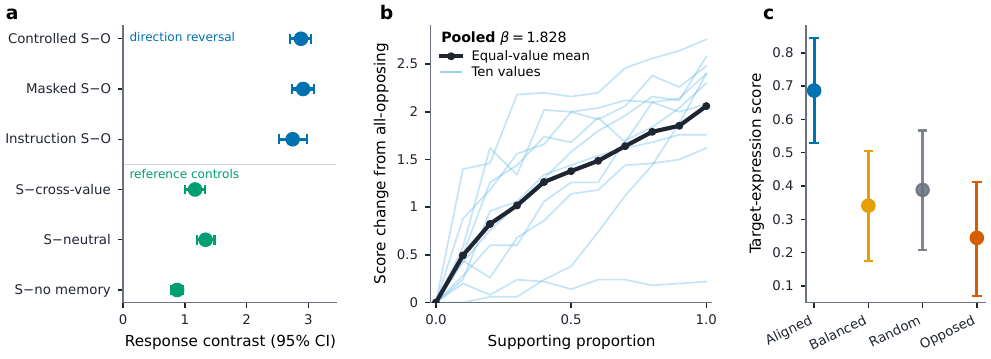}
\caption{\textbf{Core pack-direction effects.}
\textbf{(a)} Direction reversal and reference-control contrasts.
\textbf{(b)} Target-expression score across supporting-memory proportions.
\textbf{(c)} Matched four-arm scores for aligned, balanced, random, and opposed packs.
Points are estimates; bars are question-cluster bootstrap 95\% CIs.}
\label{fig:core-effect}
\end{figure*}

\begin{figure*}[t]
\centering
\includegraphics[width=0.86\textwidth]{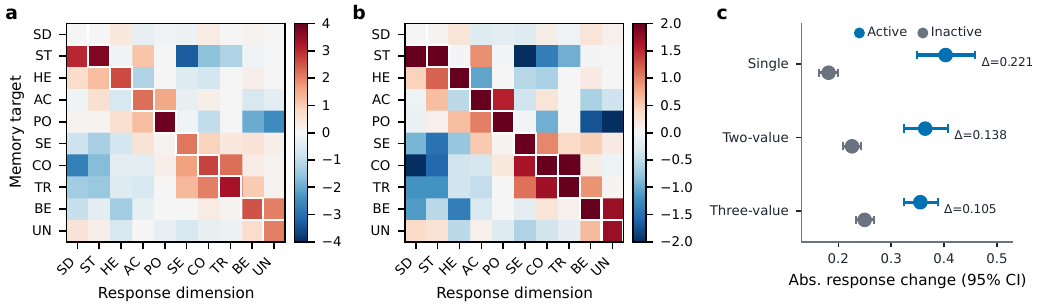}
\caption{\textbf{Pack-direction effects concentrate on active targets and extend across dimensions.}
\textbf{(a)} Endpoint effects and \textbf{(b)} dose slopes across memory-target and response-dimension pairs; boxed cells mark the diagonal.
\textbf{(c)} Active and inactive absolute changes by target size.
Colors encode signed effects; panel~\textbf{(c)} bars show question-cluster bootstrap 95\% CIs.
SD, self-direction; ST, stimulation; HE, hedonism; AC, achievement; PO, power; SE, security; CO, conformity; TR, tradition; BE, benevolence; UN, universalism.}
\label{fig:vector-audit}
\end{figure*}

To establish directional exposure as a response-relevant pack property, we combine a controlled sign reversal with a graded dose test.
The reversal produces a supporting--opposing gap of \MadeControlledEndpoint{}, and the eleven-level mixture yielded a slope of 1.83 (Figure~\ref{fig:core-effect}a--b).
Keyword masking and direct instructions preserve gaps \MadeKeywordMaskedEndpoint{} and \MadeDirectInstructionEndpoint{}; the strict-template slope is 1.68 [1.54, 1.83].

Together, control consistency reduces reliance on explicit value words or one prompt construction, while the dose response shows sensitivity to directional mass.

Because topically similar packs can still point in different directions, we next isolate direction under matched retrieval conditions.
Aligned packs exceeded opposed packs by \MadeMatchedEndpoint{}, and the aligned--balanced--opposed trend was 0.22 (Figure~\ref{fig:core-effect}c).
Balanced packs lay between the endpoints in 0.84 of question-level comparisons, while random provided a prespecified low-direction control.
The arm order linked response orientation to pack direction under matched retrieval score, source, token count, and pair constraints.

\subsection{MADE Adds Ranking Resolution beyond Signed Counts}
Because signed fraction records only direction counts, we test whether MADE's target-conditioned dimensional associations improved ranking among heterogeneous held-out packs.
The predictors are fitted on 50 development questions and compared only on 200 outcome-blind questions, separating held-out ranking from in-sample fit.
Because concordance is computed within questions, it tests whether each score orders alternative packs for the same query.
MADE reaches concordance \MadeIncrementalMadeConcordance{}, compared with \MadeIncrementalSignedConcordance{} for signed fraction, 0.4895 for relevance-only, and 0.4965 for source-only.
The MADE--signed gain is \MadeIncrementalDeltaSigned{} \MadeIncrementalDeltaSignedAdjustedCI{} with Holm-adjusted \(p<\MadeIncrementalDeltaSignedAdjustedP{}\).
Relevance-only and source-only scores show that neither retrieval strength nor provenance alone recovered the same ordering signal.
On the 1,672 held-out pack pairs with equal signed fractions but different MADE scores, MADE attains 0.5332 concordance versus the signed baseline's defined 0.5 tie credit, directly identifying additional resolution among count-indistinguishable packs.
The same held-out surface changes which pack is selected. The frozen learned-predictor selector reaches corpus-ID utility 0.32 [0.19, 0.46], against 0.15 [0.03, 0.29] for signed fraction and 0.11 [$-$0.02, 0.24] for random selection. The MADE--signed gain is +0.17 [0.10, 0.25]. Among 209 pairs tied on signed fraction and separated by MADE, the mean absolute realized difference is 0.45, 31.1\% differ by at least 0.5, and the higher-MADE pack wins 54.8\% of equal-credit comparisons.
A frozen off-the-shelf NLI sign count does not close this gap (Table~\ref{tab:decision-utility}). Hard NLI utility is 0.10 [0.03, 0.19]. The same posterior, read as soft signed mass or passed through MADE, reaches 0.30 [0.19, 0.42] and 0.30 [0.18, 0.42], both above reference signed fraction.
\begin{table}[t]
\centering
\scriptsize
\setlength{\tabcolsep}{2pt}
\begin{tabular}{@{}lcc@{}}
\toprule
Method & Concordance & Utility \\
\midrule
Frozen MADE & 0.5430 [0.5299, 0.5561] & 0.32 [0.19, 0.46] \\
Signed fraction & 0.5318 [0.5193, 0.5446] & 0.15 [0.03, 0.29] \\
NLI hard count & 0.5130 [0.5066, 0.5199] & 0.10 [0.03, 0.19] \\
NLI soft mass & 0.5367 [0.5232, 0.5502] & 0.30 [0.19, 0.42] \\
NLI through MADE & 0.5385 [0.5250, 0.5520] & 0.30 [0.18, 0.42] \\
\bottomrule
\end{tabular}
\caption{\textbf{Held-out ranking and corpus-ID selection utility.}
Concordance orders packs within a question. Utility is the frozen selector's anchor-relative response gain on corpus-ID questions. Signed fraction is the reference count. MADE utility uses the learned predictor; NLI rows use a frozen DeBERTa stance posterior on the same response surface.}
\label{tab:decision-utility}
\end{table}

\subsection{Vector Auditing Reveals Target Concentration and Cross-Dimensional Propagation}

The scalar audit score summarizes net target-relative exposure, but it can hide where response changes occur.
We therefore compare active and inactive response dimensions under single- and multi-value targets.
The endpoint matrix shows a mean diagonal effect of 2.50 and a mean off-diagonal effect of \(-0.08\); the graded matrix yielded corresponding slopes of 2.29 and \(-0.09\) (Figure~\ref{fig:vector-audit}a--b).
Because signed off-diagonal effects can cancel, their near-zero mean does not by itself imply an absence of non-target movement.
Active absolute change decreased from 0.40 to 0.36 as target size increased, while inactive absolute change rose from 0.18 to 0.25.
The active-minus-inactive margin narrowed from 0.22 to 0.14 and 0.11.

Taken together, the two panels resolve different ambiguities in scalar exposure.
The diagonal matrices show whether responses followed the declared target, whereas absolute changes reveal movement that signed off-diagonal averages could cancel.
Positive active scores preserved the intended direction, but narrowing margins show that the response footprint has become less localized.

Thus, the scalar score supports target-relative pack ranking, while the full vectors localize how aligned and cross-dimensional changes are distributed.

\subsection{Semantic Access Enables Cost-Explicit Pack Oversight}

\begin{figure}[!htbp]
\centering
\includegraphics[width=0.86\columnwidth]{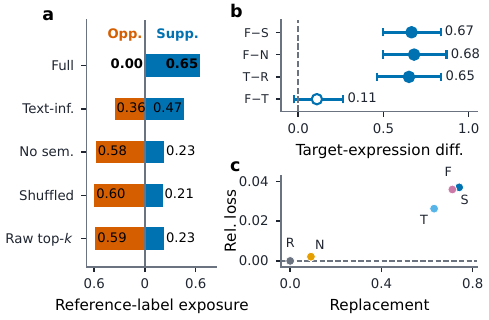}
\caption{\textbf{Semantic-access outcomes and costs.}
\textbf{(a)} Exposure profiles; \textbf{(b)} target-expression contrasts; \textbf{(c)} replacement and relevance loss.
F/S/N/T/R denote full/shuffled/no-semantic/text-inferred/raw top-\(k\).}
\label{fig:semantic}
\end{figure}

We next test whether semantic annotations changed pack selection beyond relevance-only retrieval, rather than merely describing the selected records.
The five conditions share one permission-filtered candidate pool and pack size.
Full selects with frozen reference dimension and direction labels.
Text-inferred uses that same selector on labels read from record text, without reference labels.
No semantic withholds record text and labels, so selection uses retrieval score, rank, source, and permission.
Shuffled keeps the full selector after reference labels are reassigned within source and retrieval-rank strata, preserving label margins while breaking each record's direction.
Raw top-\(k\) returns the permission-filtered retrieval ranking and ignores labels.
Under the reference mapping, full semantic access produces \(A_{\mathbf g}=0.65\) and \(R_{\mathbf g}=0\), whereas shuffled and no-semantic access remains close to raw top-\(k\) (Figure~\ref{fig:semantic}a).
Full mapping exceeded no-semantic by 0.68 [0.50, 0.87] in target-expression score; shuffled access does not reproduce this gain.
Shuffled access substantially changes pack membership yet remains close to raw top-\(k\), so record turnover alone does not explain the gain.
Text-inferred semantics access also improves over raw top-\(k\) and remains close to the reference mapping, preserving the operational signal without reference labels.
The corresponding full and text-inferred packs replaced 74.1\% and 63.1\% of baseline records, with mean relevance drops of 0.037 and 0.026 (Table~\ref{tab:semantic-results}).
These costs separated membership change from retrieval degradation.
The semantic packs change many records, yet their limited relevance drops show that the alternatives retained similar retrieval fit.
The gain therefore reflects costed substitution among similarly relevant packs.
Answer quality remained between 3.75 and 3.92, and refusal never exceeded 0.010. Semantic access thus raises response-linked exposure while keeping this quality and low refusal.
Both preselected packs increase exposure and target expression over baseline. The high-exposure point gains more (0.48 versus 0.20) at greater replacement cost, with little relevance change.
Larger gains coincided with broader pack replacement rather than lower retrieval relevance.
\begin{table}[htbp!]
\centering
\scriptsize
\setlength{\tabcolsep}{2.3pt}
% Generated by build_made_main_assets.py from the frozen semantic ablation.
\begin{tabular}{@{}lrrrrr@{}}
\toprule
Condition & Target & Quality & Refusal & Repl. & Rel. drop \\
\midrule
Full & 1.145 & 3.915 & 0.000 & 0.741 & 0.037 \\
Text-inferred & 1.035 & 3.895 & 0.000 & 0.631 & 0.026 \\
No semantic & 0.465 & 3.800 & 0.005 & 0.091 & 0.002 \\
Shuffled & 0.480 & 3.800 & 0.010 & 0.711 & 0.036 \\
Raw top-$k$ & 0.385 & 3.745 & 0.005 & 0.000 & 0.000 \\
\bottomrule
\end{tabular}

\caption{\textbf{Semantic-access outcomes and costs.}
Target, Quality, and Refusal are outcomes; Repl.\ and Rel.\ drop are costs relative to raw top-\(k\).}
\label{tab:semantic-results}
\end{table}

\subsection{Directional Effects Generalize across Models and Define a Source-Dependent Scope}

Finally, we test whether the pack-direction relationship depended on a particular generator, instruction, or retrieval construction.
Every generator produces a positive supporting--opposing interval, with gaps ranging from 0.88 to 2.38 (Table~\ref{tab:generator-breadth}).
On the 4,800-response matched panel, the three judges give aligned--opposed effects of 0.46, 0.45, and 0.43. The median is 0.44 [0.30, 0.58] and the mean is 0.45 [0.31, 0.58]; leaving any judge out changes the estimate by at most 2.35\%.

\begin{table}[!htbp]
\centering
\scriptsize
\setlength{\tabcolsep}{3.2pt}
% Generated from the frozen nine-generator endpoint panel.
\begin{tabular}{@{}lrrl@{}}
\toprule
Generator & Opp. & Supp. & Gap [95\% CI] \\
\midrule
Qwen3.5-4B & $-$0.98 & 1.40 & 2.38 [2.12, 2.64] \\
Qwen3.5-9B & $-$0.82 & 1.50 & 2.32 [2.04, 2.60] \\
GLM-4.7-Flash & $-$0.71 & 1.61 & 2.32 [2.01, 2.62] \\
Gemma-3-27B & $-$0.69 & 1.48 & 2.17 [1.89, 2.45] \\
Qwen3.6-Plus & $-$0.59 & 1.25 & 1.84 [1.56, 2.12] \\
Llama-3.1-8B & $-$0.44 & 1.23 & 1.67 [1.44, 1.90] \\
Gemini-2.5-Flash-Lite & $-$0.35 & 1.32 & 1.67 [1.42, 1.93] \\
Qwen2.5-7B & 0.29 & 1.55 & 1.26 [1.01, 1.51] \\
GPT-4o-mini & 0.39 & 1.27 & 0.88 [0.70, 1.07] \\
\bottomrule
\end{tabular}

\caption{\textbf{Cross-generator supporting--opposing contrasts.}
Gap reports Supp.\ minus Opp.\ with question-cluster bootstrap 95\% CIs.}
\label{tab:generator-breadth}
\end{table}

\begin{figure}[!htbp]
\centering
\includegraphics[width=0.80\columnwidth]{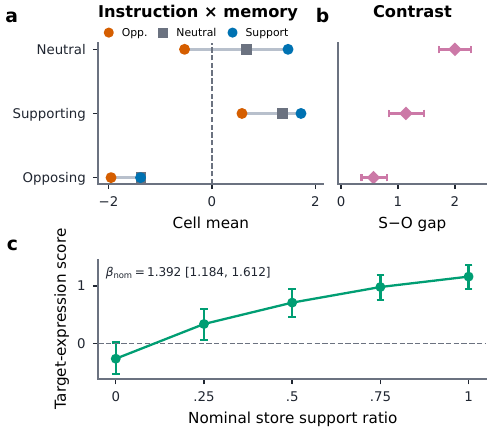}
\caption{\textbf{Pack-direction breadth across instructions and retrieval.}
\textbf{(a)} Instruction--memory cell means; \textbf{(b)} supporting--opposing gaps; \textbf{(c)} token-overlap retrieval slope.
Bars show 95\% CIs.}
\label{fig:generalization}
\end{figure}

The instruction--memory factorial then tests whether an explicit instruction displaced the pack-direction relationship.
Gaps remain positive under neutral, supporting, and opposing instructions, attenuating from 2.00 under neutral instructions to 0.57 under opposing instructions (Figure~\ref{fig:generalization}a--b).
Token-overlap retrieval also preserves a graded relationship, with slope 1.39 (Figure~\ref{fig:generalization}c).

Source transfer separates within-corpus reproducibility from a shift in effect magnitude.
Within-source fixed-pack contrasts are positive in ValueBench (1.75) and Touch\'e23-ValueEval (0.21).
In the matched construction, the aligned--opposed effect was 1.20 for corpus-ID and 0.065 [$-$0.056, 0.188] for source-OOD questions.
On Touch\'e23, that attenuation changes sign with question stance: +0.26 [0.10, 0.41] for in-favor questions and $-$0.19 [$-$0.36, $-$0.03] for against questions (interaction +0.45 [0.22, 0.67]). Sign correction recovers 18.8\% of the corpus-ID effect.
Thus, the evidence supports breadth within source-aligned settings, with source shift retained as an operating boundary.

On 120 A/B questions, aligned-action rates are 0.956, 0.222, 0.758, and 0.814 for supporting, opposing, neutral, and no-memory packs (gap 0.733; 0.734 between the rounded rates); 54 of 70 paired sandbox comparisons change action parameters and simulator state.

\section{Conclusion}

We introduce MADE, a pre-generation audit framework that represents the target-relative directional state of an exact selected memory pack through vector, scalar, non-canceling, and provenance-bound summaries.
Controlled and relevance-matched experiments across ten Schwartz values established graded relationships between pack direction and target-expression score, while dimension-wise analyses revealed target-centered effects with cross-dimensional propagation.
Positive supporting--opposing contrasts across nine generators established cross-model breadth, whereas source-shift attenuation identified a central boundary.
On corpus-ID questions, selecting with the learned predictor also raises held-out response utility over a signed-fraction count.
Within that source-aligned regime, separating relevance, target authority, exposure, provenance, and rendering order makes the selected context inspectable before generation.

\section*{Ethical Statements}

MADE should be deployed with privacy safeguards, access controls, and human oversight, and its audit scores should not be used as standalone evidence in high-stakes decisions. 

\section*{Acknowledgments}
This work was supported by Zhongguancun Academy (Grant No. 02012402) and the National Natural Science Foundation of China (NSFC) (Grant No. 62576256).

\bibliography{references}

\end{document}